\documentclass[letterpaper]{article} 
\usepackage{aaai2027}  
\usepackage[hyphens]{url}  
\usepackage{graphicx} 
\usepackage{natbib}  
\usepackage{caption} 
\usepackage{algorithm}
\usepackage{algorithmic}

\usepackage{amsmath}
\usepackage{amssymb}
\usepackage{booktabs}   
\usepackage{multirow}   
\usepackage{graphicx}   
\usepackage[table]{xcolor}  
\usepackage{adjustbox}
\usepackage{graphicx}
\usepackage{pifont}
\newcommand{\cmark}{\ding{51}}  
\newcommand{\xmark}{\ding{55}}  

\definecolor{lightpurple}{RGB}{243, 236, 252}
\newcommand{\avgcell}[1]{\cellcolor{lightpurple}#1}
\newcommand{\avgcelllast}[1]{%
  \multicolumn{1}{>{\columncolor{lightpurple}[\tabcolsep][0pt]}c@{}}{#1}%
}

\newcommand{\bodysep}[1]{%
  \multicolumn{1}{c!{\vrule width 0.5pt}}{#1}%
}

\usepackage{newfloat}
\usepackage{listings}
\DeclareCaptionStyle{ruled}{labelfont=normalfont,labelsep=colon,strut=off} 
\floatstyle{ruled}
\newfloat{listing}{tb}{lst}{}
\floatname{listing}{Listing}

\usepackage{booktabs}

\title{See Together, Understand Better, Drive Smarter: A Vision-Language Reasoning and Planning Benchmark for Cooperative Autonomous Driving}
\author{
    Ying Yuan\textsuperscript{\rm 1}\equalcontrib,
    Wenze Zhang\textsuperscript{\rm 2}\equalcontrib,
    Chunmian Lin\textsuperscript{\rm 2}\corresponding,
    Lei Yang\textsuperscript{\rm 3},\\
    Chuang Zhang\textsuperscript{\rm 4},
    Kan Guo\textsuperscript{\rm 5},
    Zhanwen Liu\textsuperscript{\rm 6}
}
\affiliations{
    \textsuperscript{\rm 1}Institute of Unmanned System, Beihang University\\
    \textsuperscript{\rm 2}‌School of Transportation Science and Engineering‌, Beihang University\\
    \textsuperscript{\rm 3}School of Mechanical and Aerospace Engineering, Nanyang Technological University\\
    \textsuperscript{\rm 4}State Key Laboratory of Intelligent Green Vehicle and Mobility, Tsinghua University\\
    \textsuperscript{\rm 5}School of Information Science and Technology, Beijing University of Technology\\
    \textsuperscript{\rm 6}School of Robotics and Embodied Intelligence, Chang'an University\\
    \{yueeing, cmlin\}@buaa.edu.cn
}

\begin{document}

\maketitle

\begin{abstract}
Multimodal Large Language Models (MLLMs) have opened a new frontier for individual-vehicle intelligence, yet their potential in vehicle-infrastructure cooperation remains conspicuously untapped.
At the core of this gap lies the absence of a rigorous benchmark tailored for the coupled demand of cross-view understanding and trajectory generation.
To this end, we introduce \textbf{CoVL-Bench}, the first vision–language reasoning and planning benchmark for cooperative driving.
Specifically, a human-in-the-loop pipeline is developed for heterogeneous-view alignment, enrichment, annotation and verification, resulting in CoVL-QA dataset with more than 10K viewpoint-specific scene description and 164K Q\&A pairs.
On the top of it, we propose CoVL-Drive, an open-ended scene comprehension and end-to-end motion planning framework that incorporates cross-view grounding (CVG) for spatially-valid correspondence with adaptive interaction modeling (AIM) for jointly spatial-temporal association across multimodal tokens.
Empirical studies demonstrate that CoVL-Drive achieves the state-of-the-art reasoning and planning performance against all counterparts, with particularly substantial relative reductions in \textit{average L2 error} and \textit{collision rate} by \textbf{35.8} and \textbf{95.0\%}, respectively.
\end{abstract}

\begin{links}
    \link{Code}{https://github.com/buaa-linx/CoVL-Bench}
\end{links}

\section{Introduction}
Cooperative autonomous driving (CAD) aims to boost driving performance by enabling autonomous vehicle to exchange perceptual information with surrounding infrastructure through vehicle-to-everything (V2X) communication.
Despite substantial advancement \cite{ICAV2X-Yan2025,V2XViTv2-Xu2025,HMCoPept-Cha2025}, limited attention has been comparatively devoted to reasoning and planning \cite{V2XQA-you2026,UnimmV2X-song2026}.
Current formulations typically regard spatial alignment as a prerequisite for feature fusion, rather than as a basis for assessing whether and how infrastructure observation influence decisions.
This gap calls for a  paradigm that broadens V2X cooperation by treating shared observations as selectively admissible rather than uniformly beneficial.

\begin{figure}[t]
    \centering
    \includegraphics[width=0.95\linewidth]{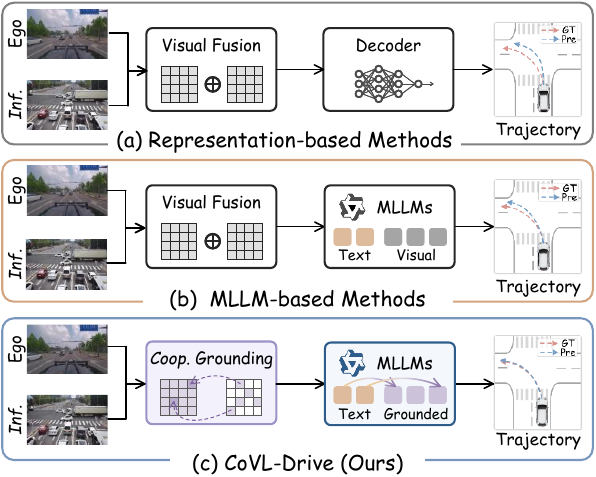}
    \caption{Three paradigms of V2X cooperative autonomous driving. (a) Representation-based methods decode trajectories from fused features; (b) MLLM-based methods encode paired images and prompts into tokens for a MLLM; (c) Ours spatially fuses multi-source features and then converts it and textual context into tokens for an MLLM.}
    \label{fig:Introduction}
\end{figure}

\begin{table*}[t]
\centering
\setlength{\tabcolsep}{1.5mm}
\begin{tabular}{lcccccccc}
\toprule
\textbf{Dataset} & \textbf{Year} & \textbf{Reality} & \textbf{Inf.} & \textbf{\# Desc.} & \textbf{\# Q\&A} & \textbf{Free form} & \textbf{Evid. Src.} & \textbf{Macro Traffic}\\
\midrule
CATS-V2V \cite{CATSV2V-Li2026}      & 2025 & Real & \xmark & -- & -- & -- & -- & -- \\
M$^3$CAD \cite{m3cad-zhu2026}        & 2025 & Sim. & \xmark & -- & -- & -- & -- & -- \\
V2X-Sim \cite{V2XSim-Li2022}       & 2021 & Sim. & \cmark & -- & -- & -- & -- & -- \\
V2X-Seq \cite{V2XSeq-Yu2023}  & 2023 & Real & \cmark & -- & -- & -- & --  & -- \\
V2XPnP-Seq \cite{V2XPnP-Zhou2025}    & 2025 & Real & \cmark & -- & -- & -- & --  & -- \\
\midrule
V2V-QA \cite{v2vllm-chiu2026}       & 2025 & Real & \xmark & -- & 1.45M & \xmark & \xmark  & \xmark \\
V2V-Got-QA \cite{v2vgot-chiu2026}   & 2025 & Real & \xmark & -- & 141k & \xmark & \xmark  & \xmark \\
VLA4CoDrive \cite{VLA4CoDrive-Boroujeni2026}  & 2026 & Sim. & \xmark & 150k & -- & \cmark & \xmark  & \xmark \\
V2X-QA \cite{V2XQA-you2026}       & 2026 & Real & \cmark & -- & 33.2k & \xmark & \xmark  & \cmark\\
\midrule
\avgcell{\textbf{CoVL-QA (Ours)}}& \avgcell{2026} & \avgcell{\textbf{Real}} & \avgcell{\cmark} & \avgcell{\textbf{10k}} & \avgcell{}\textbf{164k} & \avgcell{}\cmark\ & \avgcell{}\cmark  & \avgcell{}\cmark\\
\bottomrule
\end{tabular}
\caption{Comparison of CoVL-QA with cooperative datasets across scenario coverage, scale, Q\&A format, source attribution, and traffic coverage.
CoVL-QA extends real-world vehicle-infrastructure cooperative vision-language research from fine-grained scene interpretation to macro-level traffic reasoning.
Inf. and Evid. Src. indicate infrastructure sensing and evidence source.}
\label{tab:Compare_dataset}
\end{table*}

Existing cooperative benchmarks enable quantitative evaluation of the gains from information sharing.
As summarized in Table~\ref{tab:Compare_dataset}, early V2X datasets provide infrastructure data without language annotation \cite{V2XSim-Li2022,V2XSeq-Yu2023,V2XPnP-Zhou2025}, the latest MLLM-oriented benchmarks extend evaluation to reasoning over multimodal cooperative inputs.
Available benchmark covers only restricted cooperative settings, such as V2V communication \cite{v2vllm-chiu2026,v2vgot-chiu2026} or simulated environment \cite{VLA4CoDrive-Boroujeni2026}.
Meanwhile, V2X-QA \cite{V2XQA-you2026} confines evaluation to predefined answer choices, potentially favoring option cues over independent reasoning. 
Consequently, a benchmark that jointly evaluates comprehensive reasoning over distributed observations and high-level planning remains absent.

Inspired by MLLM-based individual vehicle autonomy, cooperative driving is undergoing a transformation from representation-based fusion to MLLM-based paradigm, as illustrated in Figure~\ref{fig:Introduction}.
The former approaches predict ego trajectories from multi-source perception features without explicitly identifying cues pertinent to future ego motion \cite{UniV2X-yu2025,OmniV2X-peng2026}.
The latter studies generate trajectory tokens from paired ego and infrastructure images with prompts, relegating cross-view geometry to implicit sequence learning \cite{V2XVLM-YOU2026}.
Thus, it is imperative not only to establish explicit spatial grounding but also to identify infrastructure cues pertinent to the planned trajectory.

To address these challenges, we establish a vision-language benchmark CoVL-Bench for cooperative reasoning and planning, which comprises a meticulously curated dataset CoVL-QA and a principled framework CoVL-Drive. 
On the one hand, we devise a human-in-the-loop annotation pipeline that encompasses instance filtering, semantic enrichment, and expert verification, then instantiate it in V2X-Seq \cite{V2XSeq-Yu2023} to construct CoVL-QA dataset.
The results contains over 10K viewpoint-specific semantic descriptions and 164K open-ended Q\&A pairs with high-level driving decisions.
On the other hand, the cooperative framework CoVL-Drive is built on cross-view grounding (CVG) and adaptive interaction modeling (AIM).
CVG grounds infrastructure evidence in the ego BEV space, admitting only spatially valid features and reweighting them via gated fusion.
Within AIM, joint reasoning over the tokenized cooperative BEV representation and language tokens generates driving rationales and predicts future trajectories.
Comprehensive experiments show that CoVL-Drive consistently outperforms in both reasoning and planning, relatively reducing \textit{average L2 error} and \textit{collision rate} by \textbf{35.8\%} and \textbf{95.0\%}, respectively.
Our key contributions are summarized as:
\begin{itemize}
    \item We present CoVL-Bench, the first benchmark for spatiotemporal reasoning and trajectory planning in vehicle-infrastructure cooperation, covering the full process from perception to driving strategy.
    \item We develop a human-in-the-loop annotation pipeline to construct CoVL-QA, which contains view-specific scene semantics and Q\&A pairs with supporting rationales.
    \item Built on it, CoVL-Drive combines cross-view grounding and adaptive interaction modeling through an MLLM to infer scene semantics and future trajectories.
    \item Extensive experiments show that CoVL-Drive outperforms existing baselines with largest gains.
\end{itemize}

\section{Related work}

\subsection{End-to-End Autonomous Driving}
End-to-end autonomous driving maps onboard sensor inputs to planned trajectories or control commands within a unified framework.
UniAD \cite{UniAD-Hu2023} first integrates perception, prediction, and planning into a unified framework and jointly optimizes them toward the final planning objective.
Subsequent studies improve the efficiency and expressiveness of this paradigm through sparse scene representations \cite{SparseDrive-Sun2025,SparseAD-Zhu2026,DriveTransformer-jia2025}, multi-modal trajectory generation \cite{GoalFlow-Xing2025}, and scalable trajectory scoring \cite{DiffusionDrive-Liao2025,diffrefiner-yin2026}.
Despite progress advancements, these works constrain individual vehicle E2E driving, whose planning is still mainly conditioned on onboard observations.
Our work provides a complementary cooperative perspective by incorporating infrastructure observations for broader scene coverage.

\begin{figure*}[t]
    \centering
    \includegraphics[width=0.93\textwidth]{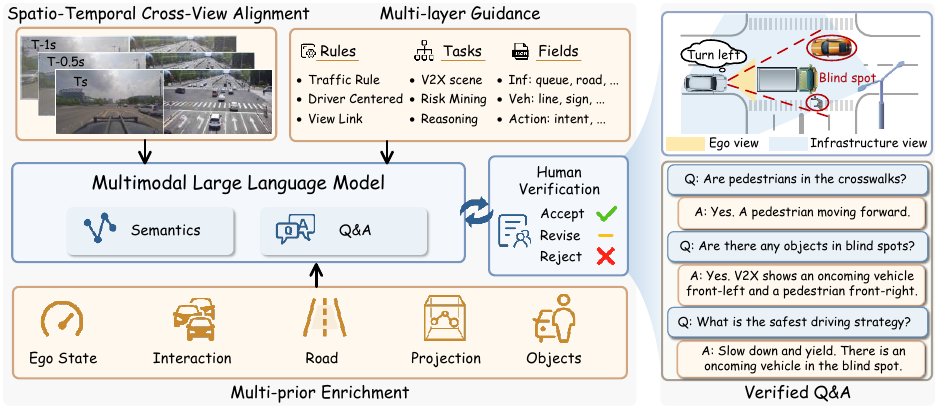}
    \caption{Overview of the human-in-the-loop annotation pipeline for CoVL-QA. It combines aligned vehicle-infrastructure observations with heterogeneous priors to guide the MLLM generate semantics and Q\&A pairs, which are verified by human experts. The results provide viewpoint-specific understanding and driving interpretation for cooperative reasoning and planning.}
    \label{fig:Annitation}
\end{figure*}

\subsection{Cooperative Autonomous Driving}
Cooperative autonomous driving extends single-vehicle intelligence by enabling agents to exchange complementary information via V2X communication.
Benchmarks such as V2X-Seq \cite{V2XSeq-Yu2023} and V2XPnP-Seq \cite{V2XPnP-Zhou2025} provide standardized scenarios for evaluating cooperative driving.
Co-MTP \cite{CoMTP-Zhang2025} addresses cooperative trajectory prediction through multi-temporal fusion.
Interpretable risk-aware representations are explored in RiskMM \cite{RiskMM-Lei2026} via cooperative risk maps.
More unified frameworks have emerged: UniV2X \cite{UniV2X-yu2025} models multi-tasks with sparse-dense hybrid V2X communication, whereas UniMM-V2X \cite{UnimmV2X-song2026} introduces MoE-enhanced multi-level fusion.
Beyond these efforts, we incorporate language into cooperative driving to make driving scenes and decisions more interpretable.

\subsection{MLLM-empowered Autonomous Driving}
MLLM-empowered methods have been widely explored in single-vehicle autonomous driving by grounding visual observations and language instructions into planning or control commands \cite{OpenEMMA-Xing2025,LightEMMA-qiao2025,evodrivevla-cao2026,ImpromptuVLA-Chi2026,onevl-lu2026}, whereas their potential in cooperative autonomous driving remains largely unexplored.
Preliminary attempts have emerged but cover only isolated aspects.
V2X-VLM \cite{V2XVLM-YOU2026} introduces VLMs into end-to-end cooperative trajectory planning, while V2X-UniPool \cite{V2XUniPool-Luo2026} builds a V2X knowledge pool for retrieval-augmented inference.
V2X-MoE \cite{V2XQA-you2026} develops viewpoint-specific experts in multiple-choice question answering, where candidate answers can provide shortcuts and weaken the assessment of genuine visual reasoning.
Overall, these approaches still struggle with multi-view spatial reasoning in cooperative driving.
We therefore integrate multi-view spatial information in the BEV space to support MLLM-based cooperative driving evaluation.

\begin{figure*}[t]
    \centering
    \includegraphics[width=\textwidth]{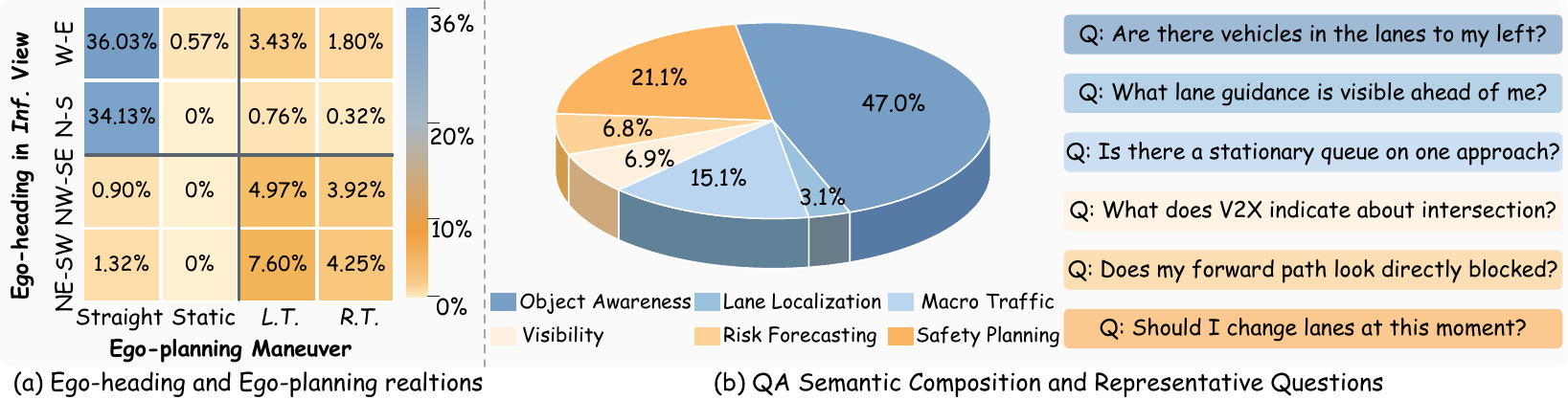}
    \caption{(a) Spatial relationship between ego-planning and  headings in infrastructure.
    The geometric divergence across views requires explicit cross-view registration.
    (b) Q\&A pairs span six semantic categories ranging from perception to decision, each illustrated by a representative question.
    W: West; E: East; N: North; S: South; \textit{L.T.}: Left Turn; \textit{R.T.}:Right Turn.}
    \label{fig:Statistics}
\end{figure*}

\section{CoVL-QA}
Based on V2X-Seq \cite{V2XSeq-Yu2023}, we construct CoVL-QA, a language-empowered V2X dataset for cooperative reasoning and planning.
CoVL-QA provides Q\&A pairs that integrate information from ego and infrastructure across infrastructure perception, augmented ego perception, and driving decision tasks.
The annotation pipeline follows a human-in-the-loop process composed of sample selection, annotation construction, and manual verification, as shown in Figure~\ref{fig:Annitation}.

\subsection{Human-in-the-Loop Annotation Pipeline}
\textbf{Spatio-Temporal Cross-View Alignment.}
Temporally, each sample contains three synchronized ego-infrastructure images within a 1.5-second window, sampled every 0.5 seconds.
The consecutive frames capture object motion, traffic evolution, and scene dynamics.
Spatially, the ego pose is mapped to a relative position cue in the infrastructure to receive $\mathcal{D}$:
\begin{equation}
    \mathcal{D} = \mathcal{Q}\left(\Pi_{\mathcal{C}}(\mathbf{s}^{ego})\right),
\end{equation}
where $\Pi_{\mathcal{C}}$ denotes projection, and $\mathcal{Q}$ maps the ego state to infrastructure position.
Thus, each sample is grounded by temporal synchronization and cross-view spatial alignment.

\textbf{Multiple Priors Enrichment.}
For each aligned instance, we organize agent motion and road topology into structured prompts.
The driving state is first parsed to extract the ego speed, position, and turning behavior.
Relative position, motion pattern, and proximity to the ego planning trajectory characterize the ego-relative interactions of each traffic agent.
Notably, agents are considered potential targets if their future behavior overlaps or approaches the ego trajectory.
From the local map, associations with nearby lanes, crosswalks, and regions provide road context for each agent.
These priors guide the MLLM to focus on driving-critical agents, occlusions, and scene factors.

\textbf{Structured Scene Semantics.} 
We adopt an MLLM, \textit{i.e.}, Gemini-3, to extract key facts and generate grounded scene semantics from dual-view images, relative position cues $\mathcal{D}$, multiple priors, and constraints.
View-aware constraints guide generation: infrastructure semantics capture global state, signal context, queueing, cross traffic, and macro observations; ego semantics reflect the local driving scene and incorporate V2X messages only confirmed by infrastructure.
High-level planning reasons about the appropriate maneuver under observed traffic conditions.
These viewpoint-specific semantics are then organized into infrastructure comprehension, vehicle comprehension, and high-level planning, serving as intermediate context for the Q\&A construction.

\textbf{Rationale-Guided Q\&A Annotation.}
Considering the linguistic strengths, another MLLM, \textit{i.e.}, GPT-5.5, is employed to convert the semantics into open-ended Q\&A pairs grounded in the synchronized visual inputs.
To keep the pairs verifiable, questions are generated from concrete answerable cues, with topics and quantities adapted to scene complexity.
Each answer is accompanied by a rationale identifying the supporting visual evidence and relevant view-specific context.
The final Q\&A annotations retain the same infrastructure-vehicle-planning organization.

\textbf{Manual Verification.}
We invite five expert annotators to verify the generated results.
For each instance, three annotators conduct independent reviews and assign a label based on visual consistency, relative-position accuracy, and decision validity.
Cases marked for revision are corrected and retained, while rejected ones are excluded.
The judgments are consolidated by majority vote, yielding acceptance, revision, and rejection rates of 90.13\%, 5.23\%, and 4.64\%, respectively.
The resulting dataset supports both driving Q\&A and scene understanding tasks.

\subsection{Data Statistics}
\textbf{Vehicle-infrastructure Spatial Relation.}
Ego headings in the infrastructure view are quantized into eight 45$^\circ$ bins and paired across opposite directions into four axes.
Figure~\ref{fig:Statistics}(a) shows their joint distribution with ego maneuvers.
A single maneuver represents multiple global headings, \textit{e.g.} Straight corresponds to either W-E or N-S, as the two labels are defined in different frames.
Thus, the observed ego-heading does not directly specify intended maneuver and must first be expressed in the ego frame.
As language can express heterogeneous correspondences in a common form, we incorporate textual descriptions into the annotation pipeline.

\textbf{Q\&A Composition.}
As shown in Figure~\ref{fig:Statistics}(b), the resulting Q\&A pairs can be described by semantics into six categories, in which 96.28\% of samples cover at least four categories.
In particular, safety planning accounts for 21.1\% of the annotations, exceeding most comprehension categories and highlighting the emphasis on reasoning from scene understanding to high-level planning.

\section{CoVL-Drive}

\begin{figure*}[t]
    \centering
    \includegraphics[width=\textwidth]{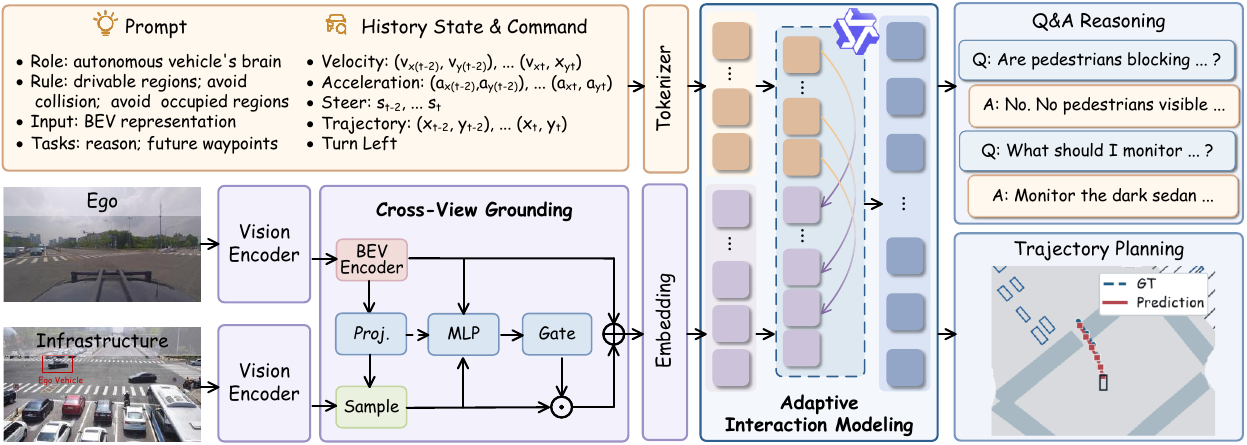}
    \caption{The architecture of CoVL-Drive. \textit{i)} Textual instructions and driving context are encoded as language tokens. \textit{ii)} Cross-view grounding fuses ego and infrastructure features into a cooperative BEV representation, which is mapped to BEV tokens. \textit{iii)} The MLLM combines both token streams to perform task-conditioned outputs for Q\&A reasoning and motion planning.}
    \label{fig:Method}
\end{figure*}

\subsection{Task Formulation}
The goal of this task is to comprehend cooperative scenes and predict ego's future trajectory by exploiting vehicle and infrastructure visual information.
Let $I_t^{ego}$, $I_t^{inf} \in \mathbb{R}^{H\times W\times3}$ represent synchronized vehicle and infrastructure images at time step $t$, and let $\mathcal{S}_t$ be ego state and $\mathcal{P}$ be text prompt.
We define $\mathcal{I}=\{I_t^{ego}, I_t^{inf}, \mathcal{S}_t, \mathcal{P}\}$.
Conditioned on these, the model defines the output probability autoregressively as:
\begin{equation}
    p_\theta(\mathcal{Z} \mid \mathcal{I}) = \prod_{k=1}^{N} p_\theta(z_k \mid z_{<k}, \mathcal{I}),
\end{equation}
where $z_{<k}$ denotes previous tokens, and $N$ is the length of $\mathcal{Z}$.
Notably, for reasoning, $\mathcal{P}$ is a question and $\mathcal{Z}$ is the corresponding answer; for future planning, they denote task instruction and future trajectories $\tau_t=\{(x_{t+k},y_{t+k})\}_{k=1}^K$ discretized into tokens, respectively.
The two tasks are trained separately under the same architecture.

\subsection{Overview}
We present CoVL-Drive, an end-to-end cooperative framework for cooperative reasoning and planning, as illustrated in Figure~\ref{fig:Method}.
The framework consists of two tightly coupled modules cross-view grounding (CVG) and adaptive interaction modeling (AIM).
In CVG, ego BEV reference points retrieve infrastructure context, which is selectively incorporated through Validity-Aware Gated Residual Fusion, ‌yielding‌ a cooperative BEV representation.
AIM models the interactions between this tokenized representation and driving context tokens, and finally generates equivalent result.

\subsection{Cross-View Grounding}
Given images $I_t^{ego}$ and $I_t^{inf}$, a shared encoder extracts multi-scale vehicle and infrastructure features, denoted $F_{ego}$ and $F_{inf}$.
To reliably leverage infrastructure information for two tasks, BEV-Guided Context Aggregation gathers infrastructure context anchored at the corresponding locations in the ego BEV, which is then selectively fused by Validity-Aware Gated Residual Fusion through a controlled BEV update.

\textbf{BEV-Guided Context Aggregation.}
Starting with learnable BEV queries, the BEV encoder aggregates $F_{ego}$ into $F_{ego}^{bev}$.
Each query $q$ is associated with predefined 3D reference points $R$, and then projected onto the infrastructure feature maps using the calibration $\mathcal{C}$:
\begin{equation}
     U, m = Proj(\mathcal{C},R),
\end{equation}
where $U$ represents the projected sampling locations, and $m\in\{0,1\}$ is the corresponding geometric validity mask.

Infrastructure features are sampled from multi-level features and normalized by $m$, establishing geometry-aware correspondence across views:
\begin{equation}
    \tilde{F}_{\text{inf}}=
    \frac{\sum_{\ell=1}^{L}\sum_{p} m_{p}\,
          \mathrm{Sample}\!\left(F^{\ell}_{\text{inf}}, U_{p}\right)}
         {\sum_{\ell=1}^{L}\sum_{p} m_{p}+\epsilon},
\end{equation}
where $p$ indexes the reference points and $\epsilon$ is a small constant.

\textbf{Validity-Aware Gated Residual Fusion.}
We derive the binary indicator M from the validity mask to identify BEV locations that contain valid samples.
The aligned feature $\tilde{F}_{inf}$ is mapped by a learnable projection $\phi(\cdot)$ into ego BEV embedding space, and then concatenated with the BEV feature to estimate an adaptive fusion gate:
\begin{equation}
    G=\sigma(MLP[F_{ego}^{bev}; \phi(\tilde{F}_{inf})])\odot M,
\end{equation}
where $\sigma(\cdot)$ denotes the sigmoid function and $M$ is broadcast over channel dimension.
The gate $G$ reweights the sampled context to retain geometrically supported responses and suppress unsupported ones.
Via a residual connection, the output augments the ego BEV and yields the cooperative BEV:
\begin{equation}
    F_{co}^{bev}=LN(F_{ego}^{bev}+G\odot\phi(\tilde{F}_{inf})).
\end{equation}

\subsection{Adaptive Interaction Modeling}
Instead of representation-based cooperative driving that learn a direct mapping from perception to future waypoints \cite{UniV2X-yu2025,UnimmV2X-song2026}, we employ a MLLM that represents ego-centric context and driving semantics in a shared token space, and perform reasoning and planning through instruction-conditioned multimodal sequence generation.

Specifically, the language instruction $P_t$ and the historical ego state $\mathcal{S}_t$ are encoded as textual tokens, while $F_{co}^{bev}$ is compressed into a compact BEV token sequence $\mathcal{T}_{\text{BEV}}$ with 2D positional encoding.
These tokens are assembled into a multimodal sequence, conditioned on which CoVL-Drive autoregressively generates the output sequence:
\begin{equation}
    \hat{\mathcal{Z}}_t = \mathrm{MLLM}\big([\,P_t;\ \mathcal{S}_t;\ \mathcal{T}_{\text{BEV}}\,]\big).
\end{equation}

The same network serves both tasks, where the instruction adaptively modulates the interaction among tokens, thereby determining the output form.
The reasoning output $\hat{\mathcal{Z}}_t$ is an open-ended answer, and the planning output is a sequence of coordinate representing the predicted trajectory $\hat{\tau}_t$.

\begin{table*}[t]
\centering
\setlength{\tabcolsep}{1mm}
\begin{small}
\begin{tabular}{@{}l*{13}{c}@{}}
\toprule
\multicolumn{1}{c}{\multirow{2}{*}{\textbf{Method}}}
& \multicolumn{4}{c}{\textbf{Scene Perception}}
& \multicolumn{4}{c}{\textbf{High-level Planning}}
& \multicolumn{4}{c}{\textbf{Average}}
& \multirow{2}{*}{\textbf{GPT Score}$\uparrow$} \\
\cmidrule(lr){2-5}
\cmidrule(lr){6-9}
\cmidrule(lr){10-13}
& BL-1 $\uparrow$
& BL-4 $\uparrow$
& CI-r $\uparrow$
& RO-L $\uparrow$
& BL-1 $\uparrow$
& BL-4 $\uparrow$
& CI-r $\uparrow$
& RO-L $\uparrow$
& BL-1 $\uparrow$
& BL-4 $\uparrow$
& CI-r $\uparrow$
& RO-L $\uparrow$
& \\
\midrule
\bodysep{Qwen3-VL-2B}
& 19.28 & 8.44 & 19.16 & \bodysep{29.69}
& 45.54 & 22.62 & 25.02 & \bodysep{47.28}
& 23.04 & 10.37 & 21.40 & 35.26
& -- \\

\bodysep{Qwen3-VL-4B}
& 21.45 & 9.38 & 20.12 & \bodysep{32.93}
& 49.25 & 25.20 & 27.18 & \bodysep{25.67}
& 25.67 & 11.66 & 22.72 & 38.28
& 79.55 \\

\bodysep{Qwen3-VL-8B}
& 33.75 & 10.93 & 16.85 & \bodysep{36.67}
& 33.84 & 9.98 & 12.89 & \bodysep{31.79}
& 33.78 & 10.67 & 15.58 & 35.12
& -- \\

\bodysep{InternVL3.5-2B}
& 38.60 & 12.89 & 15.57 & \bodysep{36.54}
& 33.23 & 9.01 & 10.69 & \bodysep{29.22}
& 36.93 & 11.67 & 14.18 & 34.22
& -- \\

\bodysep{InternVL3.5-4B}
& 20.61 & 8.91 & 18.77 & \bodysep{20.61}
& 45.12 & 22.50 & 26.35 & \bodysep{48.15}
& 24.47 & 10.95 & 21.57 & 35.93
& 78.66 \\

\bodysep{LLaVa1.5-7B}
& 52.69 & 25.95 & 26.60 & \bodysep{52.13}
& 50.67 & 26.68 & 27.87 & \bodysep{51.27}
& 52.08 & 26.20 & 27.40 & 51.86
& 81.46 \\

\bodysep{GLM4.1-9B}
& \underline{53.50} & \underline{26.82} & \underline{27.38} & \bodysep{\underline{52.58}}
& \underline{50.94} & \underline{26.84} & \underline{27.89} & \bodysep{\underline{51.38}}
& \underline{52.70} & \underline{26.85} & \underline{27.91} & \underline{52.17}
& 84.14 \\

\midrule
\bodysep{\avgcell{}\textbf{CoVL-Drive (Ours)}}
& \avgcell{}\textbf{60.29} & \avgcell{}\textbf{31.78} & \avgcell{}\textbf{29.59} & \bodysep{\avgcell{}\textbf{58.70}}
& \avgcell{}\textbf{59.70} & \avgcell{}\textbf{31.35} & \avgcell{}\textbf{29.99} & \bodysep{\avgcell{}\textbf{56.71}}
& \avgcell{}\textbf{60.10} & \avgcell{}\textbf{31.65} & \avgcell{}\textbf{30.04} & \avgcell{}\textbf{58.07}
& \avgcelllast{\textbf{84.72}} \\
\bottomrule
\end{tabular}
\end{small}
\caption{Q\&A Reasoning performance of representative methods. Scene perception and high-level planning are evaluated from the ego perspective and average reports their mean. \textbf{Bold} and \underline{underlined} values denote the \textbf{best} and \underline{second-best}, respectively.}
\label{tab:Compare_QA}
\end{table*}

\begin{table*}[t]
\setlength{\tabcolsep}{0.8mm}
\centering
\begin{small}
\begin{tabular}{lccccccccccccccccl}
\toprule
\multicolumn{1}{c}{\multirow{3}{*}[-1.2ex]{\textbf{Method}}}
& \multicolumn{1}{c}{\multirow{3}{*}[-1.2ex]{\textbf{LLM}}}
& \multicolumn{8}{c}{\textbf{ST-P3 Metrics}}
& \multicolumn{8}{c}{\textbf{UniAD Metrics}} \\
\cmidrule(lr){3-10} \cmidrule(lr){11-18}
& 
& \multicolumn{4}{c}{\textbf{L2 Error (m) $\downarrow$}}
& \multicolumn{4}{c}{\textbf{Col. Rate (\%) $\downarrow$}}
& \multicolumn{4}{c}{\textbf{L2 Error (m) $\downarrow$}}
& \multicolumn{4}{c}{\textbf{Col. Rate (\%) $\downarrow$}} \\
\cmidrule(lr){3-6} \cmidrule(lr){7-10}
\cmidrule(lr){11-14} \cmidrule(lr){15-18}
& 
& 1s & 2s & 3s & Avg.
& 1s & 2s & 3s & Avg.
& 1s & 2s & 3s & Avg.
& 1s & 2s & 3s & Avg. \\
\midrule
\multicolumn{18}{c}{\textbf{Individual Vehicle Autonomous Driving}} \\
\midrule
\bodysep{LightEMMA$^\dagger$ \cite{LightEMMA-qiao2025}}
& \bodysep{GPT-4o}
& 0.37 & 0.91 & 1.69 & 0.99
& 0.00 & 0.03 & 0.07 & \bodysep{0.03}
& 0.54 & 1.80 & 3.81 & 2.05
& 0.00 & 0.00 & 0.19 & 0.06\\
\bodysep{OpenEMMA$^\dagger$ \cite{OpenEMMA-Xing2025}}
& \bodysep{GPT-4o}
& 0.36 & 0.92 & 1.71 & 1.00
& 0.00 & 0.00 & 0.00 & \bodysep{\underline{0.00}}
& 0.54 & 1.84 & 3.86 & 2.08
& 0.00 & 0.00 & 0.00 & \textbf{0.00}\\
\bodysep{Impromptu-VLA \cite{ImpromptuVLA-Chi2026}}
& \bodysep{Qwen2-3B}
& 0.34 & 0.82 & 1.52 & 0.89
& 0.00 & 0.02 & 0.11 & \bodysep{0.04}
& 0.49 & 1.62 & 3.42 & 1.84
& 0.00 & 0.07 & 0.41 & {0.16} \\
\bodysep{VGGDrive$^\dagger$ \cite{VGGDrive-Wang2026}}
& \bodysep{Qwen2.5-7B}
& 1.07 & 1.94 & 3.19 & 2.07
& 0.06 & 0.08 & 0.13 & \bodysep{0.09}
& 1.18 & 3.45 & 6.51 & 3.72
& 0.08 & 0.15 & 0.26 & 0.16 \\
\bodysep{VGGDrive \cite{VGGDrive-Wang2026}}
& \bodysep{Qwen2.5-7B}
& 0.25 & 0.57 & 1.04 & 0.62
& 0.00 & 0.10 & 1.08 & \bodysep{0.39}
& 0.35 & 1.10 & 2.30 & 1.25
& 0.00 & 0.30 & 4.14 & 1.48 \\
\bodysep{OneVL \cite{onevl-lu2026}}
& \bodysep{Qwen3-4B}
& 0.24 & 0.56 & 1.02 & 0.61
& 0.26 & 0.40 & 0.75 & \bodysep{0.47}
& 0.35 & 1.10 & 2.25 & 1.23
& 0.48 & 0.67 & 1.77 & 0.97 \\
\bodysep{EvoDriveVLA \cite{evodrivevla-cao2026}}
& \bodysep{Qwen2.5-3B}
& 0.14 & 0.38 & 0.74 & \underline{0.42}
& 0.00 & 0.00 & 0.14 & \bodysep{0.05}
& 0.21 & 0.78 & 1.74 & \underline{0.91}
& 0.00 & 0.00 & 0.78 & 0.26\\
\bodysep{OmniDrive \cite{OmniDrive-Wang2025}}
& \bodysep{LLaVa-7B}
& 0.68 & 0.90 & 1.29 & 0.96
& 0.29 & 0.10 & 0.14 & \bodysep{0.11}
& -- & -- & -- & --
& -- & -- & -- & -- \\
\midrule
\multicolumn{18}{c}{\textbf{Cooperative Autonomous Driving }} \\
\midrule
\bodysep{Uni-V2X \cite{UniV2X-yu2025}}
& \bodysep{--}
& -- & -- & -- & --
& -- & -- & -- & \bodysep{--}
& 1.93 & 2.17 & 2.79 & 2.30
& 0.12 & 0.27 & 0.33 & 0.24 \\
\bodysep{UniMM-V2X \cite{UnimmV2X-song2026}}
& \bodysep{--}
& -- & -- & -- & --
& -- & -- & -- & \bodysep{--}
& 0.71 & 1.43 & 1.88 & 1.34
& 0.15 & 0.15 & 0.30 & 0.20\\
\midrule
\bodysep{\avgcell{}\textbf{CoVL-Drive (Ours)}}
& \bodysep{\avgcell{}Qwen3-2B}
& \avgcell{}0.14 & \avgcell{}0.36 & \avgcell{}0.71 & \avgcell{}\textbf{0.40}
& \avgcell{}0.00 & \avgcell{}0.00 & \avgcell{}0.00 & \bodysep{\avgcell{}\textbf{0.00}}
& \avgcell{}0.20 & \avgcell{}0.74 & \avgcell{}1.64 & \avgcell{}\textbf{0.86}
& \avgcell{}0.00 & \avgcell{}0.00 & \avgcell{}0.04 & \avgcell{}\underline{0.01}\\
\bottomrule
\end{tabular}
\end{small}
\caption{Trajectory planning performance of representative methods. $^\dagger$ denotes zero-shot methods. \textbf{Bold} and \underline{underlined} values denote the \textbf{best} and \underline{second-best}, respectively.}
\label{tab:Compare}
\end{table*}

\subsection{Training Loss}
We optimize CoVL-Drive in two stages.
Stage 1 shapes a metric BEV representation using object-level spatial supervision with an ego auxiliary branch:
\begin{align}
    \mathcal{L}_{\text{S1}} = 
    \mathcal{L}_{\text{det}}(\text{c}) + \lambda_{\text{ego}}\mathcal{L}_{\text{det}}(\text{e}),
    \\
    \mathcal{L}_{\mathrm{det}}=
    \lambda_{\mathrm{cls}}\mathcal{L}_{\mathrm{cls}}+
    \lambda_{\mathrm{reg}}\mathcal{L}_{\mathrm{reg}}.
\end{align}

Stage 2 applies a next-token prediction objective for task-conditioned generation:
\begin{equation}
    \mathcal{L}_{\text{S2}}=-\frac{1}{|\Omega|}\sum_{k\in\Omega}\log p_{\theta}(z_k \mid z_{<k}, \mathcal{I}).
\end{equation}

\section{Experiments}

\subsection{Experimental Settings}
\textbf{Dataset Split.}
The benchmark is split at scene level rather than randomly mixing individual frames.
Specifically, 45 scenes for training and 21 scenes for validation, leading to a more reliable evaluation on unseen scenarios.
All experiments follow the same split for fair comparison.

\textbf{Experimental Settings.}
We use BEVFormer as the BEV encoder and Qwen3 as the MLLM backbone.
The BEV encoder is optimized in Stage 1 and jointly fine-tuned with the MLLM in Stage 2.
We adopt the AdamW optimizer with a learning rate of $3\times10^{-5}$ for the MLLM and $3\times10^{-6}$ for the BEV encoder, and 5 training epochs.
All experiments are conducted on NVIDIA RTX 4090.

\textbf{Evaluation Metrics.}
We evaluate Q\&A reasoning with BLEU, ROUGE-L, CIDEr and GPT Score.
For trajectory planning, we adopt L2 Error and Collision Rate under UniAD \cite{UniAD-Hu2023} and ST-P3 \cite{stp3-hu2022}, where UniAD reports per-step result and ST-P3 uses accumulated trajectory.

\subsection{Main Results}
\textbf{Q\&A Rasoning.}
As shown in Table~\ref{tab:Compare_QA}, CoVL-Drive achieves the best performance among individual tasks and the average, but others exhibit greater task-wise disparities.
With 4B backbone, CoVL-Drive surpasses GLM-4.1-9B on the average metrics by 7.40 in BLEU-1, 4.80 in BLEU-4, 2.13 in CIDEr, 5.90 in ROUGE-L, and 0.58 in GPT Score.
This is because generic MLLM answer directly from multiview images without spatial relations.
Our method instead constructs a cooperative representation, giving the MLLM explicit access to the relevant geometry, which better supports spatial reasoning.
These results show that the gains come from cooperative spatial representations rather than model scaling.

\begin{table*}[t]
\centering
\begin{small}
\begin{tabular}{lcccccccc}
\toprule
\multicolumn{1}{c}{\multirow{2}{*}{\textbf{Backbone}}}
& \multicolumn{4}{c}{\textbf{Q\&A Metrics}}
& \multicolumn{2}{c}{\textbf{ST-P3 Metrics}}
& \multicolumn{2}{c}{\textbf{UniAD Metrics}}\\
\cmidrule(lr){2-5} \cmidrule(lr){6-7} \cmidrule(lr){8-9}
& \multicolumn{1}{c}{BL-1 $\uparrow$}
& \multicolumn{1}{c}{BL-4 $\uparrow$}
& \multicolumn{1}{c}{CI-r $\uparrow$}
& \multicolumn{1}{c}{RO-L $\uparrow$}
& \multicolumn{1}{c}{L2 (m) $\downarrow$}
& \multicolumn{1}{c}{Col. (\%) $\downarrow$}
& \multicolumn{1}{c}{L2 (m) $\downarrow$}
& \multicolumn{1}{c}{Col. (\%) $\downarrow$}\\
\midrule
\bodysep{Qwen3-VL-2B}    & 59.06  & 30.78 & 29.34          & \bodysep{57.35} & \textbf{0.40} & \bodysep{\textbf{0.00}} & \textbf{0.86} & \textbf{0.01}  \\
\bodysep{Qwen2.5-VL-3B}  & --     & --    & --             & \bodysep{-- }             & 0.52          & \bodysep{0.10}          & 1.12          & 0.32 \\
\bodysep{Qwen3-VL-4B}    & \underline{60.10}  & \underline{31.65} & \textbf{30.04} & \bodysep{\underline{58.07}} & \underline{0.41}          & \bodysep{\underline{0.05}}          & \underline{0.89}          & 0.16 \\
\bodysep{Qwen3-VL-8B}    & \textbf{60.20} & \textbf{31.83} & \underline{30.03}           & \bodysep{\textbf{58.28}} & 0.41          & \bodysep{0.06}         & 0.90 & \underline{0.1} \\
\bodysep{InternVL3.5-2B} & 57.37  & 28.78 & 27.52          & \bodysep{55.70} & --            & \bodysep{--}            & --            & --   \\
\bodysep{InternVL3.5-4B} & 58.32  & 30.07 & 28.96          & \bodysep{57.01} & --            & \bodysep{--}            & --            & --  \\
\bodysep{InternVL3.5-8B} & 59.50  & 30.66 & 29.10          & \bodysep{57.35} & --            & \bodysep{--}            & --            & -- \\
\bottomrule
\end{tabular}
\end{small}
\caption{Analysis on different backbones. Q\&A reasoning and Trajectory planning are both evaluated on the Qwen-series backbones, while the others cover Q\&A reasoning only. \textbf{Bold} and \underline{underlined} values denote the \textbf{best} and \underline{second-best}, respectively.}
\label{tab:Ablation_backbone}
\end{table*}

\textbf{Trajectory Planning.}
The planning results are summarized in Table~\ref{tab:Compare}.
Compared with individual autonomous driving baselines, CoVL-Drive achieves a better balance between trajectory accuracy and validity.
Specifically, it obtains comparable average L2 error to EvoDriveVLA, while reducing the average collision rate from 0.05 to 0 under ST-P3 and from 0.26 to 0.01 under UniAD.
This indicates that introducing roadside cues into the ego-centric planning representation is more effective than simply treating infrastructure images as additional visual inputs.
For cooperative methods, CoVL-Drive-2B further demonstrates clear advantages, reducing the average L2 error by 35.8\% and the average collision rate by 95.0\% relative to UniMM-V2X, respectively.
These results suggest that cross-view grounding contributes to more effective planning beyond fitting trajectories more accurately.

\begin{table}[t]
\centering
\setlength{\tabcolsep}{0.4mm}
\begin{small}
\begin{tabular}{ccc|cc|cc}
\toprule
\multicolumn{3}{c}{\textbf{Input Modality}}
& \multicolumn{2}{c}{\textbf{ST-P3 Metrics}}
& \multicolumn{2}{c}{\textbf{UniAD Metrics}} \\
\cmidrule(lr){1-3} \cmidrule(lr){4-5} \cmidrule(lr){6-7}
\multicolumn{1}{c}{Veh. Img.}
& \multicolumn{1}{c}{Inf. Img.}
& \multicolumn{1}{c}{BEV}
& \multicolumn{1}{c}{L2 (m) $\downarrow$}
& \multicolumn{1}{c}{Col. (\%) $\downarrow$}
& \multicolumn{1}{c}{L2 (m) $\downarrow$}
& \multicolumn{1}{c}{Col. (\%) $\downarrow$} \\
\midrule
\cmark   &         &  \bodysep{}        & 0.42 & \bodysep{0.11} & 0.89 & 0.39 \\
\cmark   & \cmark  &  \bodysep{}        & 0.44 & \bodysep{0.09} & 0.95 & 0.23 \\
         &         &  \bodysep{\cmark}  & \textbf{0.40} & \bodysep{\textbf{0.00}} & \textbf{0.86} & \textbf{0.01}  \\
\cmark   &         &  \bodysep{\cmark}  & 0.43 & \bodysep{0.02} & 0.94 & 0.12 \\
\bottomrule
\end{tabular}
\end{small}
\caption{Analysis of input modalities. BEV-based inputs provide more comprehensive spatial cues than raw image input.}
\label{tab:Ablation_input}
\end{table}

\subsection{Ablation Study}
We analyze factors that affect CoVL-Drive on variant backbone, input modality and BEV tokens.
Rather than treating variants as isolated settings, we use them to examine two questions: whether cooperative BEV provides useful spatial grounding, and how this spatial representation should be exposed to the language model.

\textbf{Effect of VLM backbone.}
Table~\ref{tab:Ablation_backbone} shows that backbone scaling affects reasoning and planning differently. 
Qwen3-VL-4B improves all language metrics over the 2B variant, whereas the 8B model offers little additional benefit.
In contrast, trajectory planning follows a different trend: Qwen3-VL-2B achieves the best results on both metrics, with no clear gain from larger backbones.
This is because CVG module already projects infrastructure observations into an ego-centric BEV, eliminating the need for the language backbone to recover cross-view geometry during planning.
We therefore adopt Qwen3-VL-4B for Q\&A reasoning and Qwen3-VL-2B for trajectory planning. 
These results favor task-aligned spatial representations over backbone scaling.

\textbf{Effect of input modality.}
Table~\ref{tab:Ablation_input} compares raw image inputs and BEV-based inputs.
Vehicle-only inputs remain competitive, while directly adding the infrastructure image does not lead to consistent improvements.
This indicates that paired images are not sufficient for reliable cooperative planning, since the model still struggle with infer cross-view geometry implicitly.
In contrast, cooperative BEV provides a more stable spatial condition by aligning dual perception.
And the benefit comes from infrastructure-enhanced spatial grounding rather than BEV tokenization alone.

\begin{figure}[t]
    \centering
    \includegraphics[width=\linewidth]{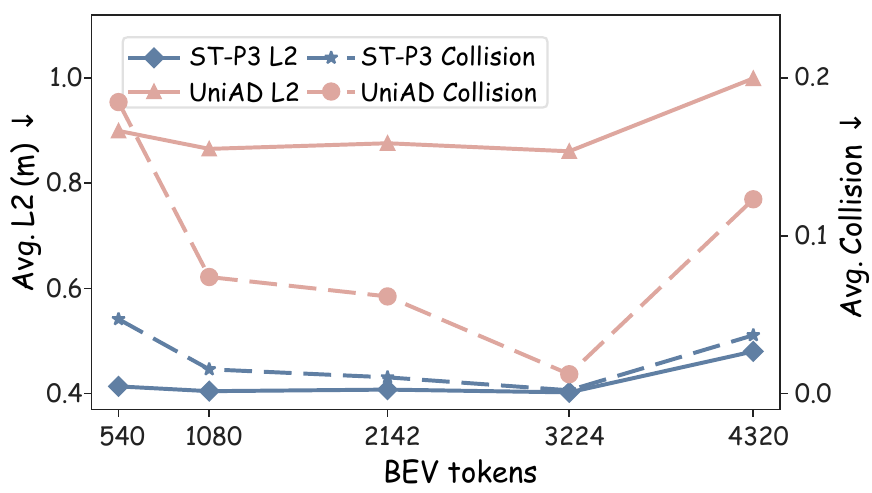}
    \caption{Analysis on BEV token budgets.} 
    \label{fig:Ablation_token}
\end{figure}

\textbf{Effect of BEV tokens.}
As shown in Fig. \ref{fig:Ablation_token}, increasing spatial detail does not yield monotonic improvements.
A small token grid excessively compresses the scene and loses fine-grained layout information.
Increasing the BEV tokens improves planning up to a moderate resolution, whereas further expansion degrades performance.
This supports our choice of a compact BEV token grid that preserves the essential metric structure without introducing redundant spatial tokens.

\section{Conclusion}
In this work, we introduce \textbf{CoVL-Bench}, a benchmark for cooperative autonomous driving in realistic scenario, with diverse annotations to evaluate ego-centric trajectory generation.
We propose \textbf{CoVL-Drive} to ground infrastructure cues into the ego-centric BEV space and unify cooperative visual evidence, language instructions, and ego states for understanding and trajectory generation.
Studies on \textbf{CoVL-QA} reveal substantial differences in how models exploit heterogeneous information.
CoVL-Drive achieves strong trajectory accuracy and validity, demonstrating the value of broader scene context for cooperative reasoning and planning.

\section*{Acknowledgments}
This work was supported by National Natural Science Foundation of China (Grant No. U24B20127, 52402394, 52672525, T2588101 and 52302397), Fundamental and Interdisciplinary Disciplines Breakthrough Plan of the Ministry of Education of China (Grant No. JYB2025XDXM123), and Beijing Natural Science Foundation (Grant No. L259015).

\bibliography{VLA-2027}

\clearpage
\begingroup
\setcounter{figure}{0}
\setcounter{table}{0}
\renewcommand{\thefigure}{S\arabic{figure}}
\renewcommand{\thetable}{S\arabic{table}}
\providecommand{\bodysepl}[1]{%
  \multicolumn{1}{l!{\vrule width 0.5pt}}{#1}%
}
\makeatletter
\def\@title{See Together, Understand Better, Drive Smarter: A Vision-Language Reasoning and Planning Benchmark for Cooperative Autonomous Driving}
\makeatother

\makeatletter
\twocolumn[{
  \centering
  \vspace*{0.2in}
  {\LARGE\bfseries \@title\par}
  \vspace{0.1in}
  {\Large\bfseries Supplementary Material\par}
  \vspace{1em}
}]
\makeatother

In this supplementary material, we first provide the CoVL-QA annotation results in greater detail.
We then report additional ablations on the training strategy and positional embeddings, followed by qualitative analyses of Cross-View Grounding and the reasoning and planning results.
The supplementary material is organized as follows:
\begin{itemize}
    \item Appendix \textbf{A} describes the annotation format and representative results of CoVL-QA.
    \item Appendix \textbf{B} offers the ablation study on trajectory planning and language reasoning, including component ablation, training strategy, positional embedding and input modality.
    \item Appendix \textbf{C} presents qualitative visualizations of the cross-view grounding and reasoning and planning results.
\end{itemize}

\section{A\ \ CoVL-QA}
CoVL-QA explicitly links driving actions to scene facts and risk evidence.
In particular, action QAs describe agent positions and motions in relation to the ego path, retaining view-specific evidence for risk assessment and maneuver selection.
In terms of diversity, CoVL-QA spans six semantic categories, with 81.45\% unique QA pairs.
Moreover, 16.92\% of vehicle QAs (11,366) and 80.90\% of action QAs (24,209) require supplementary infrastructure observations, accounting for 21.60\% of the dataset.
These results demonstrate diversity in both question content and cross-view evidence requirements, particularly for interaction-risk reasoning and driving decisions.

To illustrate the annotation structure of CoVL-QA, we present results from straight-driving and turning scenarios in Figure~\ref{fig:anno_result_a} and Figure~\ref{fig:anno_result_b}.
Each scene pairs synchronized ego and infrastructure observations with scene-level annotations and open-ended Q\&A covering object awareness, lane localization, macro-level traffic conditions, visibility, risk forecasting, and safety planning.
The questions range from identifying nearby traffic participants and road geometry to assessing potential conflicts and selecting an appropriate maneuver. In this way, the annotations connect cross-view observations with driving decisions and provide supervision for cooperative reasoning, and planning.





\section{B\ \ Experiment}

\subsection{B.1 \ \ Effect on component}
The planning ablation examines BEV-guided context aggregation (BGCA) and validity-aware gated residual fusion (VAGRF) shown in Table~\ref{tab:ablation}.
Adding BGCA reduces both L2 error and collision rate, demonstrating its effectiveness in improving the cooperative BEV representation. VAGRF further reduces L2 error and notably lowers the collision rate under UniAD.
Combining both components yields consistent improvements across all metrics, achieving an L2 error of 0.40m and 0.86m, with collision rates of 0.00\% and 0.01\% under ST-P3 and UniAD, respectively.
These results demonstrate the complementary effects of BGCA and VAGRF, the former establishes cross-view spatial correspondence, while the latter selectively fuses spatially valid features.

\begin{table}[t]
\centering
\setlength{\tabcolsep}{1.5mm}
\begin{small}
\begin{tabular}{@{}cc*{4}{c}@{}}
\toprule
\multirow{2}{*}{\textbf{BGCA}}
& \multirow{2}{*}{\textbf{VAGRF}}
& \multicolumn{2}{c}{\textbf{ST-P3}}
& \multicolumn{2}{c}{\textbf{UniAD}} \\
\cmidrule(lr){3-4}
\cmidrule(lr){5-6}
& & L2 (m) $\downarrow$ & Col. (\%) $\downarrow$
& L2 (m) $\downarrow$ & Col. (\%) $\downarrow$ \\
\midrule
& & 0.46 & 0.06 & 0.99 & 0.22 \\
$\checkmark$ & & 0.43 & 0.04 & 0.92 & 0.19 \\
& $\checkmark$ & 0.44 & 0.06 & 0.95 & 0.16 \\
$\checkmark$ & $\checkmark$
& \textbf{0.40} & \textbf{0.00}
& \textbf{0.86} & \textbf{0.01} \\
\bottomrule
\end{tabular}
\end{small}
\caption{Ablation study of BGCA and VAGRF. \textbf{Bold} value denotes the \textbf{best} result.}
\label{tab:ablation}
\end{table}

\begin{table}[t]
\centering
\begin{small}
\begin{tabular}{lcccc}
\toprule
\multicolumn{1}{l}{\multirow{2}{*}{\textbf{Training}}}
& \multicolumn{2}{c}{\textbf{ST-P3 Metrics}}
& \multicolumn{2}{c}{\textbf{UniAD Metrics}} \\
\cmidrule(lr){2-3} \cmidrule(lr){4-5}
& \multicolumn{1}{c}{L2 (m) $\downarrow$}
& \multicolumn{1}{c|}{Col. (\%) $\downarrow$}
& \multicolumn{1}{c}{L2 (m) $\downarrow$}
& \multicolumn{1}{c}{Col. (\%) $\downarrow$} \\
\midrule
\bodysepl{Joint} & \textbf{0.40} & \bodysep{\textbf{0.00}} & \textbf{0.86} & \textbf{0.01}  \\
\bodysepl{freeze} & 0.44 & \bodysep{0.04} & 0.95 & 0.14 \\
\bottomrule
\end{tabular}
\end{small}
\caption{Analysis of training paradigms of stage 2. Freeze fixes the BEV encoder, Joint fine-tunes it with the MLLM. \textbf{Bold} value denotes the \textbf{best} result.} 
\label{tab:Ablation_training}
\end{table}

\begin{table}[!t]
\centering
\begin{small}
\begin{tabular}{lcccc}
\toprule
\multicolumn{1}{l}{\multirow{2}{*}{\textbf{PE}}}
& \multicolumn{2}{c}{\textbf{ST-P3 Metrics}}
& \multicolumn{2}{c}{\textbf{UniAD Metrics}} \\
\cmidrule(lr){2-3} \cmidrule(lr){4-5}
& \multicolumn{1}{c}{L2 (m) $\downarrow$}
& \multicolumn{1}{c|}{Col. (\%) $\downarrow$}
& \multicolumn{1}{c}{L2 (m) $\downarrow$}
& \multicolumn{1}{c}{Col. (\%) $\downarrow$} \\
\midrule
\bodysepl{w/o} & 0.42 & \bodysep{0.05} & 0.89 & \ 0.20  \\
\bodysepl{MLP} & \underline{0.41} & \bodysep{0.01} & \underline{0.89} & 0.07 \\
\bodysepl{Learnable} & 0.45 & \bodysep{\textbf{0.00}} & 0.97 & \textbf{0.01} \\
\bodysepl{Sinusoidal} & \textbf{0.40} & \bodysep{\underline{0.00}} & \textbf{0.86} & \underline{0.01} \\
\bottomrule
\end{tabular}
\end{small}
\caption{Analysis of positional embedding in BEV tokenization. \textbf{Bold} and \underline{underlined} values denote the \textbf{best} and \underline{second-best}, respectively.} 

\label{tab:Ablation_position}
\end{table}

\subsection{B.2 \ \ Effect on training strategy}
We examine how the cooperative BEV representation should be trained with MLLM in Table~\ref{tab:Ablation_training}.
Joint fine-tuning consistently improves both L2 error and collision rate over freezing the BEV encoder.
This suggests that the Stage 1 BEV encoder provides a strong spatial initialization, but freezing its parameters limits adaptation to the task-conditioned planning objective. 
Joint optimization instead better aligns the cooperative BEV representation with trajectory generation, resulting in more accurate and reliable planning.


\begin{table*}[t]
\centering
\setlength{\tabcolsep}{2mm}
\begin{small}
\begin{tabular}{cccc|cc|cc|cc}
\toprule
\multicolumn{4}{c|}{\textbf{Input Modality}}
& \multicolumn{2}{c|}{\textbf{Scene Perception}}
& \multicolumn{2}{c|}{\textbf{High-level Planning}}
& \multicolumn{2}{c}{\textbf{Overall}} \\
\cmidrule(lr){1-4}
\cmidrule(lr){5-6}
\cmidrule(lr){7-8}
\cmidrule(lr){9-10}
\multicolumn{2}{c}{\textbf{RGB}}
& \multicolumn{2}{c|}{\textbf{BEV}}
& \multirow{2}{*}{RO-L $\uparrow$}
& \multirow{2}{*}{GPT Score $\uparrow$}
& \multirow{2}{*}{RO-L $\uparrow$}
& \multirow{2}{*}{GPT Score $\uparrow$}
& \multirow{2}{*}{RO-L $\uparrow$}
& \multirow{2}{*}{GPT Score $\uparrow$} \\
\cmidrule(lr){1-2}
\cmidrule(lr){3-4}
Veh. Img.
& Inf. Img.
& Veh. BEV
& Inf. BEV
& & & & & & \\
\midrule
\cmark & & &
& 58.51 & 82.97
& 49.06 & 71.92
& 55.51 & 79.47 \\

\cmark & \cmark & &
& \textbf{59.64} & \textbf{84.65}
& \underline{50.13} & \underline{76.58}
& \underline{56.63} & \underline{82.09} \\

& & \cmark &
& 56.59 & 77.75
& 47.64 & 67.82
& 53.76 & 74.60 \\

& & \cmark & \cmark
& \underline{58.70} & \underline{83.85}
& \textbf{56.71} & \textbf{86.60}
& \textbf{58.07} & \textbf{84.72} \\
\bottomrule
\end{tabular}
\end{small}
\caption{Ablation study of input modalities and representations for cooperative Q\&A reasoning.
\textbf{Bold} and \underline{underlined} values denote the \textbf{best} and \underline{second-best}, respectively.}
\label{tab:Ablation_view}
\end{table*}

\subsection{B.3 \ \ Effect on positional embedding}
Table~\ref{tab:Ablation_position} compares four positional embedding (PE) schemes for BEV tokens.
Removing PE changes the L2 error only slightly, but noticeably increases the collision rate.
Learnable PE achieves the lowest collision rate at the cost of higher L2 error, while MLP-based embeddings improve collision performance without sacrificing trajectory accuracy.
In contrast, sinusoidal PE achieves the lowest L2 errors under both evaluation protocols and remains competitive in collision rate, offering the best overall balance.
These findings indicate that preserving geometric consistency is more critical than increasing the expressiveness of position mapping. 
Sinusoidal PE preserves this correspondence and therefore better supports trajectory generation by the MLLM.

\subsection{B.4\ \ Effect on reasoning input modality}
Table~\ref{tab:Ablation_view} compares four input configurations across RGB and BEV representations. Adding infrastructure image to vehicle image consistently improves all reasoning metrics, demonstrating the complementary value of roadside observations. However, using vehicle BEV alone yields lower scores than vehicle RGB across all metrics. In contrast, combining vehicle and infrastructure BEV achieves the best performance in high-level planning and overall evaluation, improving ROUGE-L and GPT Score from 50.13 and 76.58 to 56.71 and 86.60, respectively, compared with cooperative RGB inputs. Although cooperative RGB achieves the highest scores in scene perception, these results suggest that cross-view BEV representations are particularly beneficial for high-level driving reasoning, where spatially aligned infrastructure cues provide complementary context.

\section{C\ \ Visualization}
\subsection{C.1\ \ Cross-View Grounding}
Figure~\ref{fig:bev} visualizes the grounding process with synchronized ego and infrastructure views. 
The ego BEV responds mainly within the vehicle’s forward view and weakens in occluded and lateral regions, whereas the infrastructure sensor captures the intersection and cross traffic more clearly.
In the first row, the infrastructure view captures traffic cues on the blind-spot.
In the fourth row, regions weakly represented in the ego BEV are enhanced in the cooperative BEV through the infrastructure observations.
Consistent with this pattern, the corresponding gate maps concentrate the fusion weights on geometrically valid regions that provide complementary context, particularly in lateral and intersection areas.
Thus, cross-view grounding aligns information from both view in ego-centric BEV space and provides structured visual representation for reasoning and planning.

\subsection{C.2\ \ Reasoning and planning}
Figure~\ref{fig:planning} presents representative results of CoVL-Drive under different scenarios.
Instances cover diverse driving behaviors, including straight driving, left turns, right turns, and stationary states, covering common challenging driving patterns.
Across these scenarios, the predicted trajectories closely follow the ground truth while conforming to lane directions and intersection layouts. 
For straight cases, the predicted trajectories remain well aligned with the drivable corridor; for turning cases, CoVL-Drive follows the intended path curvature,  without evident oscillation or lateral drift.
These observations suggest that CoVL-Drive can translate cooperative scene representations into geometrically consistent and executable plans across different maneuvers.

In addition to trajectory planning, the visualization also demonstrates scene-aware Q\&A reasoning ability of CoVL-Drive.
The infrastructure view supplements the ego observation by capturing distant and occluded regions that are poorly observed from the vehicle.
Based on cooperative representation, CoVL-Drive identifies decision-relevant regions (e.g., crosswalks, curbside areas, and intersection conflict zones) and determines an appropriate driving response, such as proceeding, slowing down, or maintaining a safe following distance.
These results highlight two capabilities of CoVL-Drive, feasible trajectory prediction and interpretable reasoning grounded in the cooperative scene.

\begin{figure*}[!t]
    \centering
    \includegraphics[
        pagebox=cropbox,
        width=\textwidth,
        keepaspectratio
    ]{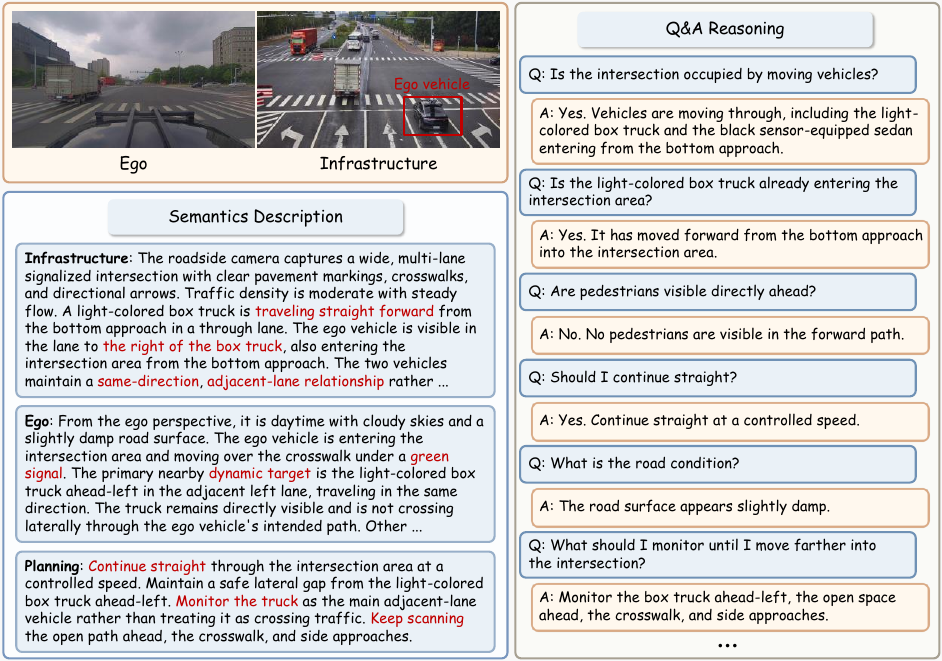}
    \caption{CoVL-QA annotations for a straight-driving scenario. The annotations include scene semantics and multi-turn Q\&A centered on the ego perception, the infrastructure perception, and the high-level planning.}
    \label{fig:anno_result_a}
\end{figure*}

\begin{figure*}
    \centering
    \includegraphics[width=\textwidth]{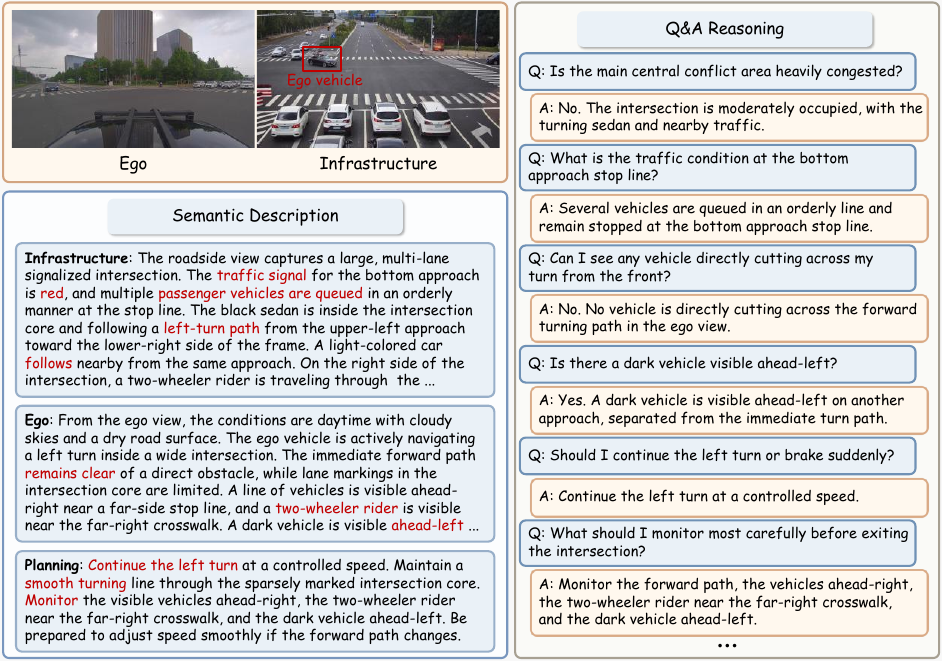}
    \caption{CoVL-QA annotations for a turning scenario. The annotations include scene semantics and multi-turn Q\&A centered on the ego perception, the infrastructure perception, and the high-level planning.}
    \label{fig:anno_result_b}
\end{figure*}


\begin{figure*}
    \centering
    \includegraphics[width=\textwidth]{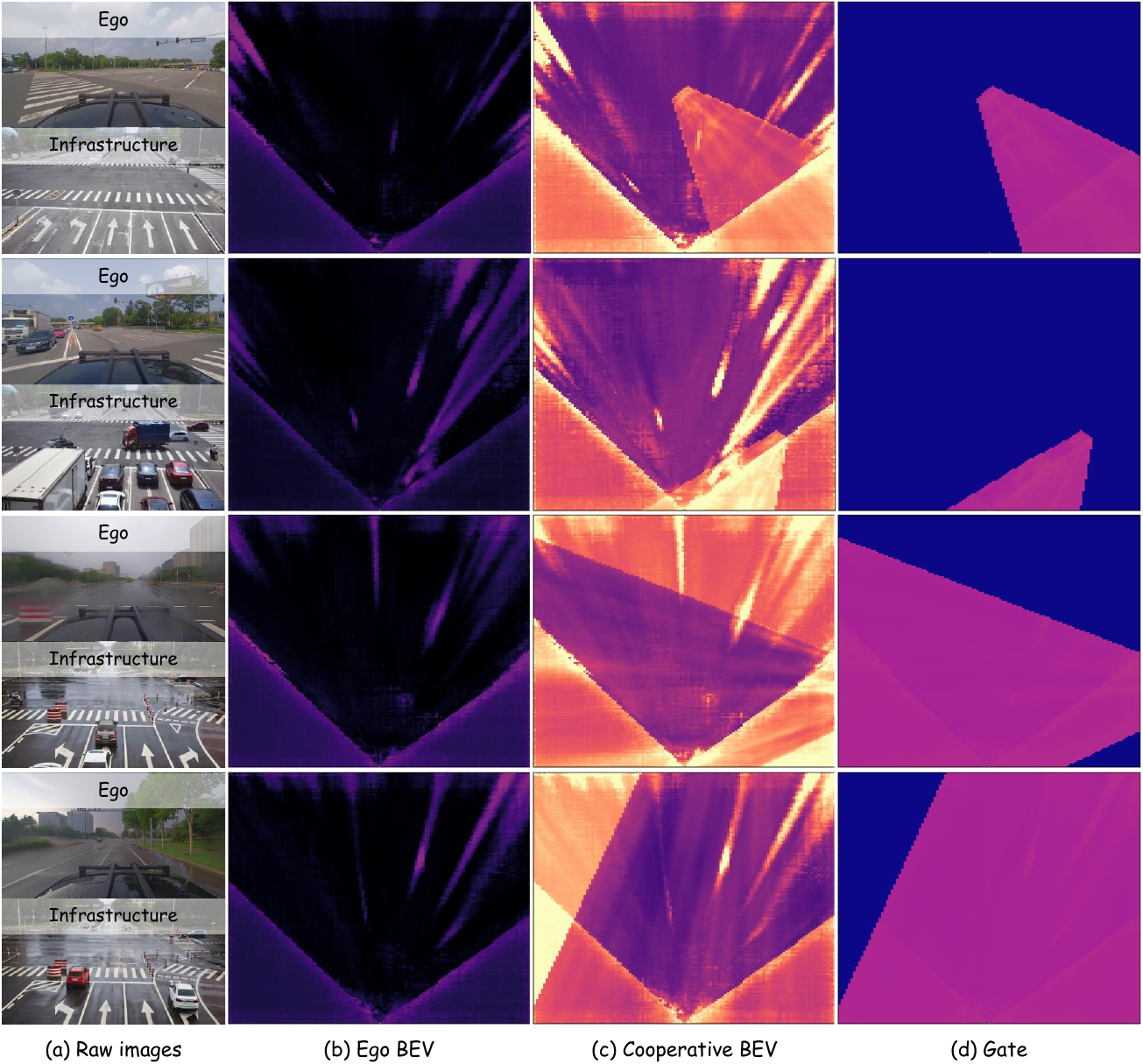}
    \caption{Qualitative visualizations of Cross-View Grounding on BEV representation. The BEV maps are visualized in the ego coordinate system, with the ego vehicle located at the bottom center and the forward direction pointing upward. After incorporating infrastructure representation, the cooperative BEV shows stronger responses in regions covered by the roadside view. The gate map visualizes the learned soft fusion weights for infrastructure features, where purple regions indicate stronger weighting of the roadside branch. The matched enhancement in the cooperative BEV and gate map shows that the CVG selectively injects infrastructure observation into the ego-centric BEV representation rather than uniformly merging both views.}
    \label{fig:bev}
\end{figure*}

\begin{figure*}
    \centering
    \includegraphics[width=\textwidth]{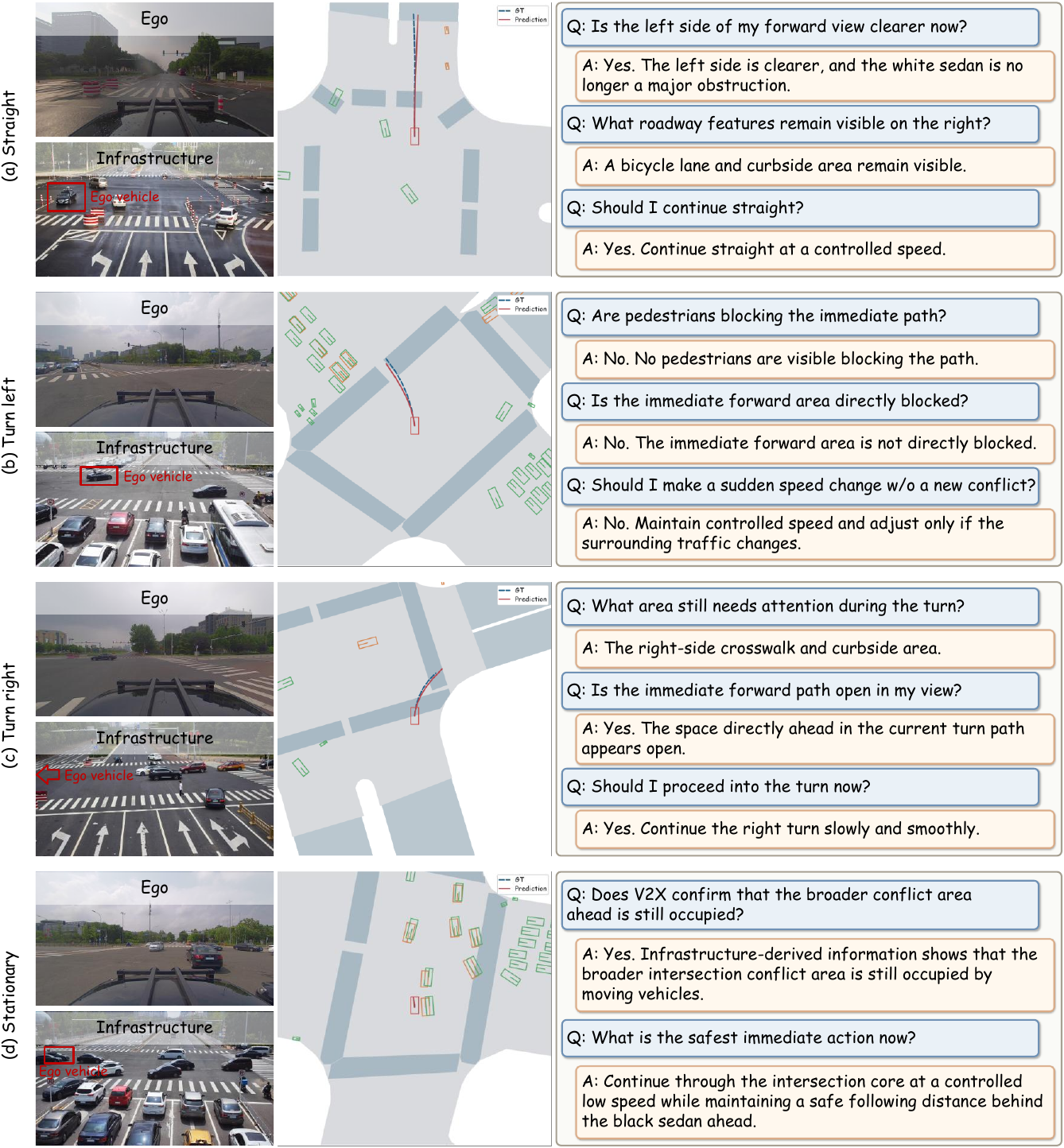}
    \caption{Qualitative visualizations of CoVL-Drive with various scenes on planning and reasoning. CoVL-Drive performs both tasks within a cooperative autonomous driving framework. The predicted trajectory conforms to the local road geometry, while the generated response reflects scene-level reasoning over ego and infrastructure observations.}
    \label{fig:planning}
\end{figure*}



\bigskip



\clearpage
\endgroup

\end{document}